%% file: main.tex
\documentclass[10pt]{article}
\usepackage[a4paper,margin=2.5cm]{geometry}
\usepackage[utf8]{inputenc}
\usepackage[T1]{fontenc}
\usepackage[english]{babel}
\usepackage{amsmath,amssymb}
\usepackage{bm}
\usepackage{graphicx}
\usepackage{float}
\graphicspath{{figures/}}
\usepackage{booktabs}
\usepackage[numbers,sort&compress]{natbib}
\usepackage{hyperref}

\title{Fuzzy Prototype Network for Unsupervised Discovery of Compact Prototypes\\
for Minimal-Supervision Classification}
\author{%
Yuri Gurov\and Alexander Yusupov\and Andrey Sukhanov}
\date{}

\begin{document}
\maketitle

\begin{abstract}

We present the Fuzzy Prototype Network (FPN), a compact convolutional
encoder with explicit fuzzy prototype terms. 
Training uses augmented views and a self-supervised objective without ground-truth class labels. 
We evaluate minimal supervision, in which labels are supplied for a small set of selected
training images at the readout stage. On MNIST, USPS, and Fashion-MNIST,
fixed-budget experiments compare the membership classifier with ridge
regression on the same labeled representatives and with a random-image ridge
control. The FPN readout exceeds the random control on MNIST and USPS, while
ridge is slightly more accurate in common-budget comparisons. Fashion-MNIST
results depend on label budget and class coverage. Additional clustering
diagnostics and additional baselines show higher mean purity for
FPN on MNIST and USPS, while FPN and SwAV are comparable on Fashion-MNIST.
\end{abstract}

\input{introduction}
\input{method}
\input{experiments}
\input{discussion}
\input{conclusion}

\section*{Reproducibility}
Code and configurations: \url{https://github.com/kenoma/pytorch-fuzzy}.

Detailed run manifests and artifact paths are documented in the accompanying
README.

\section*{Declaration of generative AI assistance}
During preparation, a large language model assisted with English editing and
\LaTeX{} typesetting. The authors reviewed the draft and take full
responsibility for its content.

\bibliographystyle{unsrtnat}
\bibliography{references}
\end{document}

%% file: introduction.tex
\section{Introduction}
\label{sec:intro}

Prototypical models make image classification easier to inspect. Instead of
only producing a label, they provide explicit visual elements that a person
can examine and name. This is useful when labeling an entire dataset is
expensive but a small number of examples can be shown to a human annotator.

Most existing approaches use prototypes differently. Deep embedded clustering
methods such as DEC and IDEC learn cluster centers and target distributions,
but typically rely on autoencoder pretraining and an assignment
head~\cite{xie2016dec,guo2017idec}. Prototypical Networks use class
prototypes in an episodic setting for few-shot
learning~\cite{snell2017protonets}, and ProtoPNet uses prototype parts for
interpretable image recognition~\cite{chen2019protonet}. Fuzzy and
possibilistic clustering instead treat membership as a degree of typicality
rather than assignment to a whole class~\cite{krishnapuram1993possibilistic,feng2020deepfuzzy}.
The Fuzzy Prototype Network (FPN) follows the last view. Its terms model
local properties of the latent space, not whole classes.

In FPN, a convolutional encoder maps an image to an embedding, and a fuzzy
layer represents that embedding through learnable prototype terms. Each term
has a center and a learned metric. Training uses two augmented views of each
image and a self-supervised objective without ground-truth class labels.

We use \emph{minimal supervision} to mean that model training is label-free,
while class labels are supplied for a small set of selected training images
at the readout stage. This differs from fully unsupervised clustering, where
no labels are used at any stage. In few-shot learning, labeled examples train
the classifier from scratch. In FPN, by contrast, the encoder is trained
without labels, and labels are
used only afterward to fit the readout classifier.

We evaluate FPN on MNIST~\cite{lecun1998mnist}, USPS~\cite{hull1994usps},
and Fashion-MNIST~\cite{xiao2017fmnist}. The main experiments use fixed
label budgets and compare the FPN membership readout with ridge regression
on the same labeled images and with a random-image ridge control. Additional
clustering diagnostics and additional baselines are reported
separately.

%% file: method.tex
\section{Method}
\label{sec:method}

\subsection{Prototype learning}
The Fuzzy Prototype Network consists of a convolutional encoder and a fuzzy
layer with learnable prototype terms. Each term has a center and a learned
metric. Its response measures typicality with respect to that term. Training
uses two augmented views of each image and a self-supervised swapped-
prediction objective without ground-truth class labels. Geometric
regularizers encourage compact centers, suppress foreign responses, and
encourage coverage and sparse activations.

\subsection{Minimal-supervision readout}
After training, representative training images are selected without labels.
Ground-truth labels of the selected images simulate human labels, while test
labels are used only for final scoring. For classification, memberships of the
labeled terms are aggregated by class. The ridge control is fitted on exactly
the same labeled representatives, while the random control uses randomly
selected labeled images.

\subsection{Clustering diagnostics}
For additional clustering diagnostics, a prototype co-activation graph is
constructed from unlabeled training memberships. Communities are detected
without supplying the class count. The graph is post-hoc and does not feed
back into training.

%% file: experiments.tex
\section{Experiments}
\label{sec:experiments}

\subsection{Protocol}
We evaluate the trained models without further training for the readout
experiments. MNIST and Fashion-MNIST use the standard $60{,}000$ training and
$10{,}000$ test splits. USPS uses the standard $7{,}291$ training and $2{,}007$
test images at $16\times16$ resolution. Ground-truth labels are used only to
simulate human labels for selected training images and to score final
predictions.

\subsection{Fixed label budgets}
Table~\ref{tab:fixed-budget} reports classification accuracy in percent.
FPN and ridge classifiers use the same labeled representatives. The random
control is a ridge classifier trained on randomly selected images with the
same budget. Class-count columns report how many distinct labels occur in
the selected labeled sets, not an estimate of the dataset's true class
count.

\begin{table}[t]
  \centering
  \caption{Fixed-label-budget classification results. Values are mean $\pm$
  sample standard deviation over multiple independent runs. FPN ACC is ordinary test
  classification accuracy, not clustering ACC.}
  \label{tab:fixed-budget}
  \scriptsize
  \begin{tabular}{lrrrrrr}
    \toprule
    Dataset & $B$ & FPN ACC & Ridge ACC & Random ridge ACC &
    FPN classes & Random classes \\
    \midrule
    MNIST & 10 & 58.5 $\pm$ 5.6 & 61.0 $\pm$ 8.0 & 49.1 $\pm$ 5.2 & 7.5 $\pm$ 1.2 & 6.3 $\pm$ 0.7 \\
    MNIST & 20 & 84.6 $\pm$ 5.5 & 86.1 $\pm$ 6.2 & 72.3 $\pm$ 6.0 & 9.7 $\pm$ 0.7 & 9.3 $\pm$ 0.7 \\
    MNIST & 32 & 95.6 $\pm$ 2.0 & 96.0 $\pm$ 1.6 & 81.6 $\pm$ 4.9 & 10.0 $\pm$ 0.0 & 9.7 $\pm$ 0.5 \\
    USPS & 10 & 55.0 $\pm$ 3.6 & 58.0 $\pm$ 4.0 & 47.0 $\pm$ 4.6 & 6.8 $\pm$ 0.8 & 6.1 $\pm$ 0.7 \\
    USPS & 20 & 75.9 $\pm$ 2.9 & 77.2 $\pm$ 2.9 & 63.8 $\pm$ 8.5 & 9.6 $\pm$ 0.5 & 8.0 $\pm$ 1.1 \\
    USPS & 32 & 86.8 $\pm$ 1.5 & 87.6 $\pm$ 2.2 & 73.5 $\pm$ 6.2 & 10.0 $\pm$ 0.0 & 9.2 $\pm$ 0.8 \\
    Fashion-MNIST & 10 & 26.1 $\pm$ 6.6 & 27.2 $\pm$ 4.4 & 30.5 $\pm$ 4.4 & 4.3 $\pm$ 0.7 & 6.5 $\pm$ 1.1 \\
    Fashion-MNIST & 20 & 36.4 $\pm$ 4.8 & 38.7 $\pm$ 3.2 & 36.1 $\pm$ 6.5 & 7.1 $\pm$ 1.0 & 8.7 $\pm$ 1.1 \\
    Fashion-MNIST & 32 & 47.4 $\pm$ 3.5 & 48.2 $\pm$ 2.7 & 44.8 $\pm$ 4.8 & 8.9 $\pm$ 0.9 & 9.5 $\pm$ 0.7 \\
    \bottomrule
  \end{tabular}
\end{table}

The FPN membership readout exceeds the random control on MNIST and USPS at
all reported budgets. The ridge control is slightly more accurate than the
FPN readout in these common-budget comparisons. On Fashion-MNIST, the
random control is stronger at budget $10$, the means are close at budget
$20$, and FPN has a higher mean at budget $32$. The ridge comparison
isolates selection because both classifiers use the same representatives.
The random comparison changes both selection and readout. The class-count
columns show that small-budget results are also affected by incomplete
semantic class coverage.

As a separate diagnostic, Table~\ref{tab:all-prototypes} reports the case
where every term prototype is labeled.

\begin{table}[t]
  \centering
  \caption{All-prototypes diagnostic. All term representatives are labeled.
  Values are mean $\pm$ sample standard deviation over multiple independent runs.}
  \label{tab:all-prototypes}
  \small
  \begin{tabular}{lrrr}
    \toprule
    Dataset & Labels & FPN ACC & Ridge ACC \\
    \midrule
    MNIST & 32 & 95.6 $\pm$ 2.0 & 96.0 $\pm$ 1.6 \\
    USPS & 64 & 92.9 $\pm$ 0.8 & 93.5 $\pm$ 1.0 \\
    Fashion-MNIST & 128 & 78.2 $\pm$ 1.8 & 68.7 $\pm$ 3.7 \\
    \bottomrule
  \end{tabular}
\end{table}

For MNIST, the all-prototypes setting coincides with budget $32$ because all
$32$ terms are labeled. USPS and Fashion-MNIST use $64$ and $128$ labels,
respectively. In these two cases the labeling budget and the number of
labeled terms change together, so the higher accuracy accompanies a larger
budget without isolating budget alone. In this diagnostic, FPN exceeds
ridge on Fashion-MNIST, while ridge remains slightly more accurate on MNIST
and USPS.

\subsection{Clustering diagnostics}
For comparison with deep embedded clustering, Table~\ref{tab:clustering}
reports automatic graph clustering metrics. The graph construction and community
detection are defined in Section~\ref{sec:method}. These are post-hoc
diagnostics, separate from the fixed-budget term-level classification
experiments.

\begin{table}[t]
  \centering
  \caption{Clustering diagnostics. ACC is Hungarian cluster
  accuracy after optimal one-to-one matching~\cite{kuhn1955hungarian}. NMI,
  ARI, and purity use test labels only for evaluation. Values are mean
  $\pm$ sample standard deviation over multiple independent runs.}
  \label{tab:clustering}
  \scriptsize
  \begin{tabular}{lrrrrr}
    \toprule
    Dataset & Communities & ACC & NMI & ARI & Purity \\
    \midrule
    MNIST & 9.2 $\pm$ 0.6 & 88.9 $\pm$ 6.4 & 91.2 $\pm$ 2.9 & 85.3 $\pm$ 7.0 & 88.9 $\pm$ 6.4 \\
    USPS & 14.9 $\pm$ 2.0 & 80.7 $\pm$ 4.3 & 79.8 $\pm$ 2.5 & 76.5 $\pm$ 4.2 & 86.9 $\pm$ 3.2 \\
    Fashion-MNIST & 13.2 $\pm$ 0.6 & 58.1 $\pm$ 2.7 & 64.5 $\pm$ 2.3 & 47.7 $\pm$ 3.4 & 69.1 $\pm$ 1.8 \\
    \bottomrule
  \end{tabular}
\end{table}

The automatic readout does not uniformly recover semantic classes.
Community counts and clustering accuracy vary across datasets and runs.
Purity and ACC are different quantities. For MNIST they agree per run in
these runs, while they differ on USPS and Fashion-MNIST. The resulting
partitions should not be conflated with the fixed-budget classification
results above.

\subsection{Baselines}
Table~\ref{tab:baselines} compares FPN with autoencoder + k-means, VQ-VAE,
and SwAV using the same encoder architecture, total trainable parameter
budget, and number of prototypes/codes/clusters. ACC is Hungarian cluster
accuracy. Purity is support-weighted. Values are mean $\pm$ sample standard
deviation over multiple independent runs.

\begin{table}[t]
  \centering
  \caption{Baseline comparison. All methods have exactly
  the FPN total parameter count. The Comm. column reports the observed number
  of active clusters, which can be smaller than the codebook size for VQ-VAE.
  Bold values indicate the best mean within each dataset and metric. Values
  tied at displayed precision are both bold.}
  \label{tab:baselines}
  \scriptsize
  \begin{tabular}{llrrrrrr}
    \toprule
    Dataset & Method & Params & Comm. & Purity & ACC & NMI & ARI \\
    \midrule
    MNIST & FPN & 153.7K & 32.0 $\pm$ 0.0 & \textbf{96.1 $\pm$ 1.5} & \textbf{46.3 $\pm$ 3.5} & \textbf{76.7 $\pm$ 1.1} & \textbf{49.5 $\pm$ 1.9} \\
    MNIST & AE + k-means & 153.7K & 32.0 $\pm$ 0.0 & 73.3 $\pm$ 2.4 & 29.8 $\pm$ 1.2 & 51.8 $\pm$ 1.8 & 26.8 $\pm$ 1.5 \\
    MNIST & VQ-VAE & 153.7K & 24.2 $\pm$ 3.2 & 54.1 $\pm$ 3.7 & 32.2 $\pm$ 3.4 & 39.6 $\pm$ 2.1 & 21.9 $\pm$ 2.1 \\
    MNIST & SwAV & 153.7K & 32.0 $\pm$ 0.0 & 78.2 $\pm$ 3.2 & 30.2 $\pm$ 1.2 & 58.3 $\pm$ 2.2 & 30.1 $\pm$ 1.7 \\
    \midrule
    USPS & FPN & 125.5K & 62.6 $\pm$ 1.2 & \textbf{93.4 $\pm$ 0.7} & \textbf{37.6 $\pm$ 2.9} & \textbf{67.2 $\pm$ 1.1} & \textbf{38.2 $\pm$ 2.8} \\
    USPS & AE + k-means & 125.5K & 64.0 $\pm$ 0.0 & 85.0 $\pm$ 1.9 & 21.3 $\pm$ 1.0 & 56.5 $\pm$ 1.5 & 21.4 $\pm$ 1.4 \\
    USPS & VQ-VAE & 125.5K & 31.4 $\pm$ 4.9 & 63.1 $\pm$ 4.1 & \textbf{37.6 $\pm$ 2.6} & 45.0 $\pm$ 2.0 & 27.4 $\pm$ 2.7 \\
    USPS & SwAV & 125.5K & 64.0 $\pm$ 0.0 & 83.8 $\pm$ 1.8 & 17.6 $\pm$ 0.7 & 56.0 $\pm$ 0.9 & 17.2 $\pm$ 0.5 \\
    \midrule
    Fashion-MNIST & FPN & 746.8K & 128.0 $\pm$ 0.0 & 81.4 $\pm$ 0.9 & \textbf{14.6 $\pm$ 1.5} & \textbf{52.3 $\pm$ 0.5} & \textbf{12.7 $\pm$ 1.1} \\
    Fashion-MNIST & AE + k-means & 746.8K & 128.0 $\pm$ 0.0 & 77.5 $\pm$ 0.6 & 10.9 $\pm$ 0.6 & 48.2 $\pm$ 0.4 & 9.9 $\pm$ 0.5 \\
    Fashion-MNIST & VQ-VAE & 746.8K & 117.9 $\pm$ 30.2 & 72.1 $\pm$ 2.2 & 13.0 $\pm$ 6.6 & 46.4 $\pm$ 1.1 & 11.4 $\pm$ 5.5 \\
    Fashion-MNIST & SwAV & 746.8K & 128.0 $\pm$ 0.0 & \textbf{82.1 $\pm$ 0.5} & 10.2 $\pm$ 0.5 & 51.8 $\pm$ 0.3 & 10.2 $\pm$ 0.4 \\
    \bottomrule
  \end{tabular}
\end{table}

FPN achieves the highest mean purity on MNIST and USPS. On Fashion-MNIST,
SwAV is slightly higher ($82.1$ versus $81.4$), a difference within run
variability. AE and VQ-VAE are lower. Thus, the baseline comparison supports
a purity advantage on MNIST and USPS, while FPN and SwAV are comparable on
Fashion-MNIST.

\subsection{Prototype galleries}
\begin{figure}[H]
  \centering
  \includegraphics[width=0.72\linewidth]{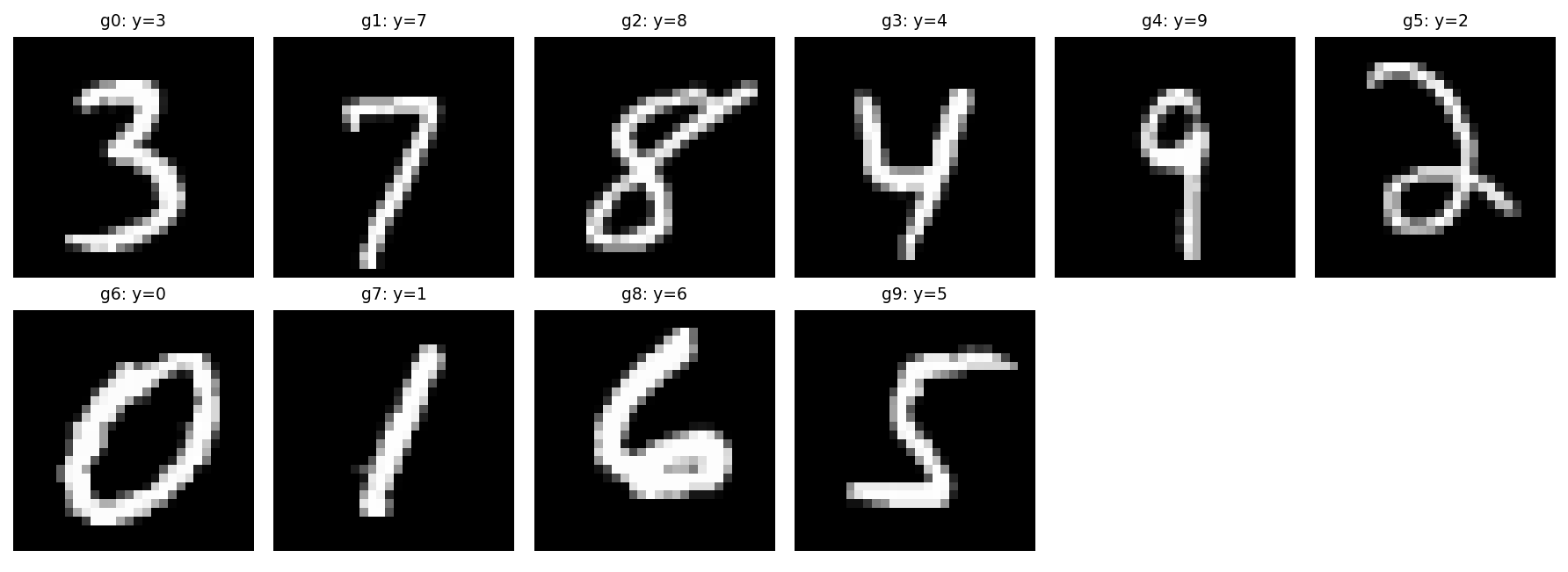}
  \caption{MNIST community gallery. In each panel, $g$ is the community
  index and $y$ the original class label of the selected training image.}
  \label{fig:mnist-prototypes}
\end{figure}

\begin{figure}[H]
  \centering
  \includegraphics[width=0.72\linewidth]{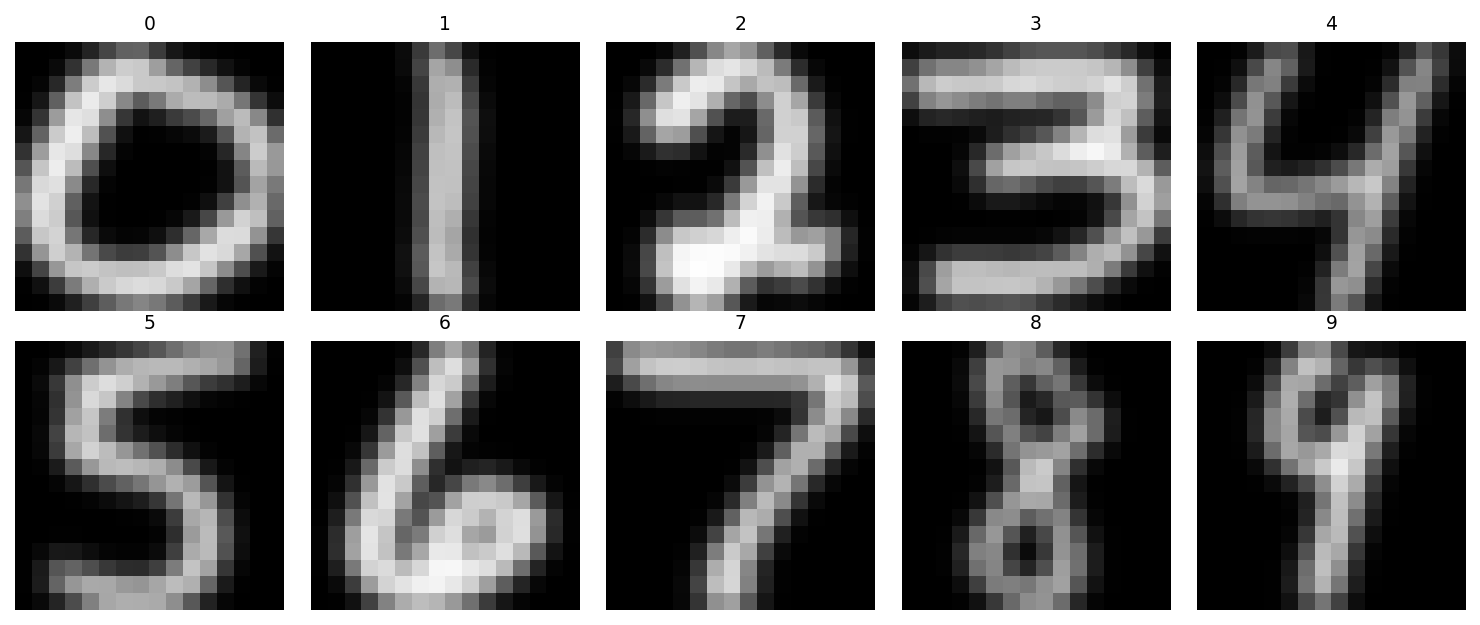}
  \caption{USPS class gallery with all ten digit classes. Each panel shows one
  training image per class. Titles are original class labels.}
  \label{fig:usps-prototypes}
\end{figure}

\begin{figure}[H]
  \centering
  \includegraphics[width=0.72\linewidth]{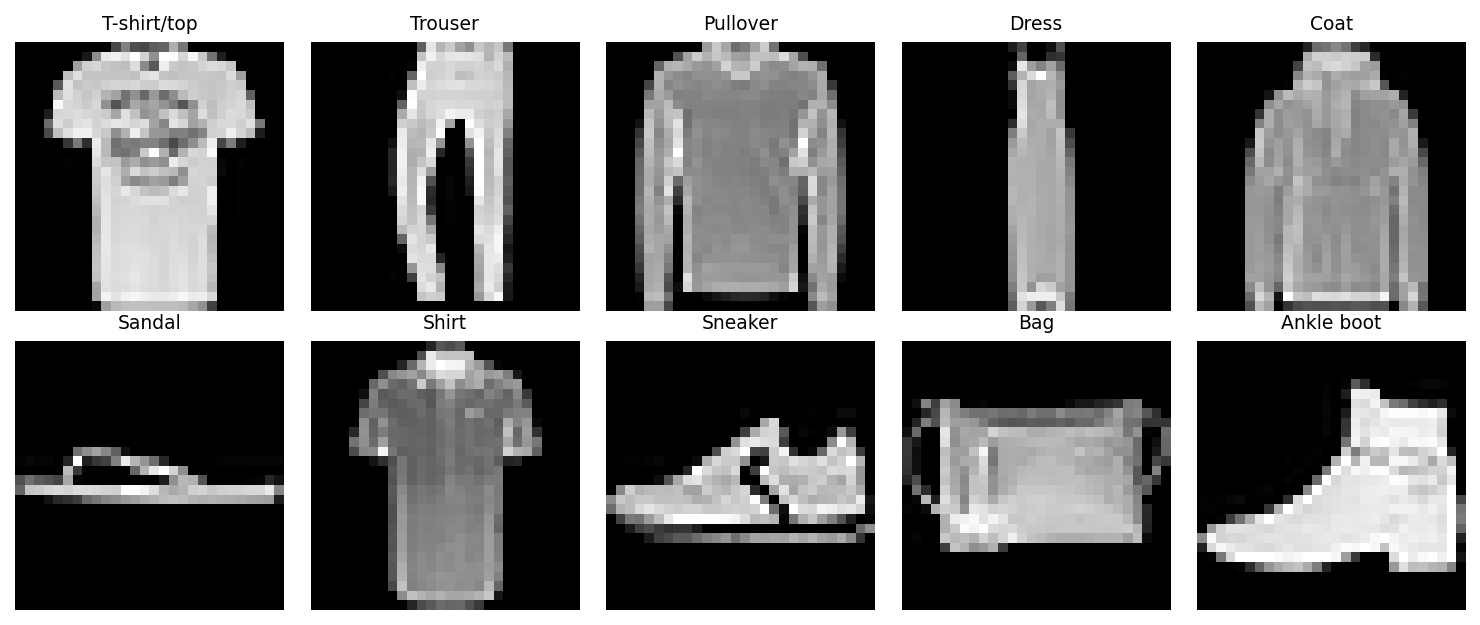}
  \caption{Fashion-MNIST class gallery with all ten classes. Panel titles use
  class names. Both coherent and ambiguous or mixed representatives are
  visible.}
  \label{fig:fashion-prototypes}
\end{figure}

Figures~\ref{fig:mnist-prototypes}--\ref{fig:fashion-prototypes} show
representatives selected for visualization. The MNIST gallery shows graph-auto
communities. The USPS and Fashion-MNIST galleries show one representative per
class, selected from existing label-free term representatives. Ground-truth
labels are used only to choose panels and titles. These are qualitative
examples, not a human interpretability study.

%% file: discussion.tex
\section{Discussion}
\label{sec:discussion}

The fixed-budget results depend on label budget, class coverage, and readout
choice. On Fashion-MNIST, the random control is stronger at budget $10$, the
methods are comparable at budget $20$, and FPN has a higher mean at budget
$32$. Ridge is slightly more accurate than the FPN readout in common-budget
comparisons. Clustering diagnostics are lower and more variable than
all-prototypes classification accuracy, so the evaluation settings answer
different questions.

Results vary across datasets and runs, and no formal significance test is
reported.

The human labeling process is simulated. The ridge control is a linear
baseline, not an active-learning algorithm. No controlled retraining with a
smaller prototype count is reported here.

%% file: conclusion.tex
\section{Conclusion}
\label{sec:conclusion}

We presented the Fuzzy Prototype Network as a compact, label-free prototype
learner for minimal-supervision classification. Fixed-budget experiments
show that the FPN membership readout exceeds a random-image ridge control
on MNIST and USPS, while ridge is slightly more accurate in common-budget
comparisons. On Fashion-MNIST, the results depend on label budget and class
coverage.

The all-prototypes diagnostic uses more labels and is not directly
comparable to the fixed-budget results. In that diagnostic, FPN exceeds
ridge on Fashion-MNIST. Clustering diagnostics are reported
separately and show variable community recovery across datasets and runs.
Additional baselines show higher mean purity for FPN on MNIST and
USPS, while FPN and SwAV are comparable on Fashion-MNIST.
A real human labeling study and active-learning experiments remain future
work.